# AttendCAM: a simple, better and reliable way for vision transformer interpretability

**Authors:**

Haotong Shi[1†], Linlin Yang[2†], Yawen Zheng[1], Butuo Li[2], Yiyue Xu[2], Ling Zhang[1], Xiao Zhong[2], Anlong Yuan[1], Zhoujun Yuan[1], Linlin Wang[2*], Taotao Dong[1*]

†These authors contributed equally: Haotong Shi, Linlin Yang

**Affiliations:**

[1] *Department of Obstetrics and Gynecology, Qilu Hospital of Shandong University, No.107 Wenhua West Road, Jinan 250012, Shandong Province, China.*

[2] *Department of Radiation Oncology, Shandong Cancer Hospital and Institute, Shandong First Medical University and Shandong Academy of Medical Sciences, 440 Jiyan Road, Jinan 250117, Shandong, China*

**Corresponding authors:**

Linlin Wang: llwang@sdfmu.edu.cn,

Taotao Dong: calculuscancer@163.com.

**Emails:**

Haotong Shi: haotongshi@mail.sdu.edu.cn

Linlin Yang: yanglin3926@163.com

Yawen Zheng: zhengyawen1993@gmail.com

Butuo Li: li_bust@163.com

Yiyue Xu: xuyiyuy@163.com

Ling Zhang: qyzl63417@163.com

Xiao Zhong: Zhongxiao9908@163.com

Anlong Yuan: yuananlong2024@163.com

Zhoujun Yuan: yuanzhoujun123@163.com

# Abstract

Transformer architecture has been becoming an indispensable component in computer vision field. To obtain visualization maps for Vision Transformer (ViT), current technique either rely on attention maps, or on other techniques such as combination of relevance back propagation with attention gradients. In this work, we accomplished ViT visualization simply and reliably using derivatives of attention map of last layer in ViT. Specifically, we first constructed a one hot array indicating the desired class as 1, which was then multiplied with original prediction values to obtain visualization scores. Second, classical back propagation and chain rules were used for visualization scores mentioned above, and derivatives of attention map of last layer in ViT were calculated and visualized. Third, pixel regions excised by our heatmap has been tested for classification accuracy, and it is found that its classification performance is linearly correlated with original model performance and architecture. Our technique was benchmarked on open-sourced datasets. Compared with existing ViT interpretability methods, our technique was much simpler, more efficient and more or less predictable.

# 1. Introduction

Transformer and its variants have been becoming most cutting-edged technique in nearly every benchmark of natural language processing (NLP) [1-4]. In Computer Vision (CV), Vision Transformer (ViT) has long been established as most advanced technique in classical computer vision task, including image recognition [5, 6] and object detection [7]. Besides, other advanced computer vision self-supervised meta-architecture including MAE, DINO, I-JEPA as well as V-JEPA also adopted these ViT models [8-11]. ViT models are so important that techniques which could visualize its process of decision making are urgently needed. On one hand, such visualization techniques could facilitate precise understanding of ViT model mechanism and reassurance of its performance. On the other hand, given lots of “time-event” follow-up types of data exist in medicine and industry, visualization of original image may help further analysis or even intervention of image subregions.

One of essential components of ViT is self-attention module [12, 13], which assign a paired attention score for every two tokens that correspond precisely to specific two-dimensional space position on original image [6, 7]. Thus, it is naturally to consider these attention map as interpretable scores when trying to visualize ViT models [1, 7, 14, 15]. Besides, it has long been recognized that deeper neural layers could extract more semantic information, which leads to subsequent work of integration of several layers of attention maps. Rollout method [16, 17]assumes that superficial layers of attention map could be combined linearly with deeper layers of map, and such integrated map could be used for ViT visualization. Performance of rollout method seems to be slightly improved compared with that of attention map from single layer. However, as we will see in this work, attention map itself, which has been used for model visualization since ear of CNN is not only unnecessary, but also produce visualization perturbation due to irrelevant class features on the same map.

GradCAM belongs to second line of model visualization technique which is based on derivatives of model weights and that of original image [18]. In its original CNN version, researchers first reset derivatives of feedforward prediction values, in which derivatives of desired class be set as 1 while that of other classes be set as 0. Such derivatives of prediction values would then be back propagated through all neural layers back to the original image. Finally, derivatives of last convolutional layer (named coarse map) as well as that of original image (named delicate map) would be collected and pointwise multiplied for final ViT visualization. We basically followed this technique line, yet we find that derivatives of last attention map without any enhancement of original image could serve as a simple, better, and much reliable way for ViT visualization.

Third ViT visualization technique takes advantages of relevance back propagation methods. Total relevance score is set fixed as 1 at last layer of neural nets which will be back propagated through all neural nets according to Taylor decomposition [19]. This technique has already been tried in ViT visualization previously, but was only successfully performed in partial layers [20]. Hila() proposed three innovative solutions for difficulties of relevance back propagation in ViT [21]. First, they proposed a specific relevance back propagation rule to solve negative values caused by GELU activation function in neural nets. Second, they proposed a normalization norm for non-parametric layer including matrix multiplication as well as skip connection in ViT. Third, they multiplied relevance scores with derivative scores for every layer, which would further be integrated through all neural layers. In their work, this technique achieved best performance for ViT visualization.

Our technique proposed here has solid theoretical basis. It has long been recognized that deeper neural layer may have better global feature extraction abilities. However, exact size and shape of model weights as well as that of its derivatives (e.g., CNN and its derivatives) may not be matched perfectly with that of original images. Yet, v vector of self-attention in ViT could correspond to patches of original image. Besides, multiplication of weights of v with derivatives of attention outputs equals to derivatives of attention map. Thus, through visualization of derivatives of attention map, we not only take advantage of shape of v vector but also use its feature extraction abilities. To our best of knowledge, we are the first to use derivatives of last attention map solely for vision transformer visualization. We named our method as AttendCAM, which means Attention derivatives method for Class Activation Mapping.

Besides, we also quantitatively analyzed kinds of interpretability techniques mentioned above among types of ViT models using widely accepted benchmark datasets. Results of experiments mentioned above suggest that our interpretability method is simple, better, and predictable among various kinds of techniques. Given potential importance of ViT interpretability in “time-event” types of data in medicine and industry, we believe that our method may necessitate more focus and validation in near future. We did not perform similar benchmark tests in NLP or LLM due to shortage of computing powers.

## 2. Related works

### Interpretability of Transformers

In classical computer vision field, given convolutional network, various methods have been proposed to generate an heatmap that could explain relevant pixels related to specific classes. However, little work has been done to further explore visualization of vision transformers. And as mentioned earlier, much of such work focused on attention scores. Most of these methods belong to one of three methods: input image features, derivative based methods, as well as attribution methods.

Input image features: Raw attention and rollout method belong to this line of visualization technique. Raw attention method will extract attention feature map from single layer of ViT, and then treat it as a relevant score table for visualization [1, 7, 14]. Rollout method is an upgraded version of such technique [16], which recognize that deeper layer may have more semantic information, and thus such technique will integrate feature maps across multiple layers. In the classical paper in which ViT was first proposed, it is the rollout method that has been used for model visualization. However, main limitations for raw attention and rollout method are that they only have forward propagation, and thus are not class specific and could only be used for superficial analysis for representative ability of ViT.

Derivative based method will take advantage of derivatives of every neural layer for visualization, in which derivatives are calculated through back propagation. Traditionally, we will multiply derivative of weights in one neural layer with that of input image for better visualization, which was first proposed as a form of “derivative * input value” [22]. “Integrated derivative” method [23] will first calculate mean value of derivatives across multiple layers and perform linear interpolation using size of input image. Then, averaged derivatives across layers will be multiplied with input value. “Smoothed derivative” method [24] will first use input derivatives for visualization, and then, through rounds of iterations, a random gaussian noise will be gradually added onto the input image for smoothing. Two drawbacks exist for such techniques: (1) they are still class non-specific. Derivatives of irrelevant classes will cause perturbation on visualization; (2) they still rely more or less on input image pixels.

“GradCAM” [18] is a class specific technique, which will multiply derivatives of deepest layer with that of input image. This technique is a class specific method and could produce stable results. Thus, some researchers have already used this technique in some downstream tasks such as weakly supervised semantic tasks [25]. However, original version of GradCAM took advantage of CNN network for visualization and thus derivatives of last convolutional layer are rather coarse. And therefore, it needed to be augmented with derivatives of original image. To our best of knowledge, we are the first to show that for ViT models, derivatives of attention map is delicate enough for high quality visualization. We also proved that attention map itself as well as derivatives of original image are not necessary for ViT visualization.

“Attribution method” belongs to third type of visualization. “Deep Taylor Decomposing

(DTD)” framework provides theoretical basis for attribution method [19]. Layer-wise Relevance Propagation (LRP) [26], partial LRP [20], Relative Attributing Propagation (RAP) [27], Attribution Guided Factorization (AGF) [28], Deep Learning Important FeaTures (Deep LIFT) [29], and deep SHapley Additive exPlanations (SHAP) [30] all belongs to this type of methods. This type of method will first set the scalar value as 1 at last neural layer, and then back propagate such decision layer-wisely to the input image according to DTD principles. Although most of these types of techniques are class non-specific, contrast LRP [31] and softmax derivative LRP [32] could obtain class specific visualization. These methods could visualize intended class and other classes simultaneously, which are then contrasted between each other to obtain desired class specific visualization. However, matrix multiplication, GELU activation as well as skip connection will cause special problems during attribution process for ViT models. Hila et al., have solved such problems mentioned above and also achieved best benchmark results for ViT interpretability until recently [21].

Other types of visualization methods that have not been categorized include: activation back propagation techniques [33], activation maximization techniques [34], importance-based techniques [35-40] as well as perturbation techniques [31, 41]. Perturbation techniques could impose minimal changes onto input image, and impacts of such changes on network decision making will be observed. Such a technique is very intuitive and could be used for black box models including ViT directly. Yet, they are very expensive for computation cost when producing such heatmaps.

We here inherited technique line of derivative based heatmap such as GradCAM. Yet, we have proposed three important innovations: (1) we performed GradCAM-like technique in ViT models and proved that without use of original image or its derivatives, derivative of last attention map is delicate enough for optimal visualization; (2) we also proved that although weights of $v$ in last attention module is a kind of non-parametric neural layer, multiplication of weights of $v$ with derivatives of attention outputs equals to derivatives of attention map, which could obtain best visualization results until now; (3) we for the first time show quantitatively that classification performance of visualization heatmap depends on both of classification abilities of original ViT models and numbers of heads in self-attention modules. More heads module has, less performance the corresponding heatmap shows.

# 3. Methods

We first proposed a visualization function for ViT models. Then, we back propagated scores of visualization function and obtained derivatives of attention map in last neural layer of ViT for final visualization.

## 3.1 Classical binary logistic loss function and calculation of its derivatives for prediction values.

In the classical binary logistic regression, we use $x$ to represent input value, $\omega$ represents weights, $b$ represents bias, and $\sigma$ represents sigmoid function. We use $\hat{y}$ to represent prediction values, and $y$ represents true labels. Formulas for calculation of loss function are as follows:

Formula 1:

$\hat{y} = \sigma(\omega T x + b)$, in which $\sigma = \frac{1}{1+e^{-z}}$

Formula 2:

if $y = 1: P(y|x) = \hat{y}$; while if $y = 0: P(y|x) = 1 - \hat{y}$

Formula 3:

$$P(y|x) = \hat{y}^{y} \times (1 - \hat{y})^{(1-y)}$$

Formula 4:

$$\log P(y|x) = \log \hat{y} \times y + \log(1 - \hat{y}) \times (1 - y) = -L(\hat{y}, y)$$

$$L(\hat{y}, y) = -\log P(y|x) = -\left(\log \hat{y} \times y + \log(1 - \hat{y}) \times (1 - y)\right)$$

Formula 5:

$$\frac{\mathrm{dL}(\hat{y}, y)}{\mathrm{d}\hat{y}} = -\left(\frac{y}{\hat{y}} - \frac{1 - y}{1 - \hat{y}}\right)$$

For binary classification task, conditional probability formulas covered both the condition of $y = 1$ and $y = 0$ (formula 2 and 3). Loss function, which was calculated by negative log transformation of conditional probability, also covered different conditions of labels (formula 4). Finally, back propagation of loss function for prediction values (formula 5) also considered all classes. Hinted by these formulas, we could first devise a specialized visualization function with the aim of setting derivatives of desired class as 1 while that of the other classes as 0. Details of visualization function were described as follows.

## 3.2 Definition of visualization function and derivatives for predictive values.

Thus, we here try to construct a visualization function. First, we construct a one-hot array in which desired visualization class has been set as 1 while other classes be set as 0. Second, we multiply this one-hot array with prediction values to obtain visualization scores. Thus, when we calculate derivatives of visualization scores for prediction value, only derivative at desired class has actual value of 1 while derivatives at the other positions be set as 0. According to chain rule of calculus, only visualized class will have actual derivative to be back propagated through whole neural nets.

First, we constructed a one dimensional one-hot array $\mathrm{H}$ ($\mathrm{H} \in R^c$) in which $c$ denotes length of array that is equal to number of predictive classes. Value on desired position is set as 1, while values on other positions are 0. We calculated visualization scores $Vs$ and its derivatives $dVs(\hat{y}, \mathrm{H})$ for prediction values using following formulas.

Formula 6:

$$Vs = \sum_{i=1}^{c} (\hat{y} \times \mathrm{H})$$

Formula 7:

$$\frac{dVs(\hat{y}, \mathrm{H})}{d\hat{y}} = \mathrm{H}$$

$Vs$ denotes visualization scores, $\hat{y}$ denotes original prediction values of model, $\mathrm{H}$ is the one dimensional one-hot array. From formula 7, we can find that derivatives of $Vs$ for $\hat{y}$ exactly equals to $\mathrm{H}$, which means that only desired visualization class has actual derivative values that could be propagated through neural nets.

## 3.3 Computing interpretable map from attention block in last layer.

Assume $M$ is a transformer model which has $L$ layers, in which layer nearest to input be denoted as layer 0, while layer nearest to output be denoted as layer $L - 1$. Every layer of transformer model has a self-attention module, a linear layer as well as skip connections which have been connected in a specific way [1].

Input image will first be cropped as 16 * 16 sized patches with convolutional kernel. Number of patches be denoted as $n - 1$, dimension of which will be denoted as $d$. Then, input tokens will be concatenated with $cls$ token, which will finally be projected into a classification probability vector $\hat{y}$ in the last multi-layer perceptron (MLP) layer. In every self-attention module, input tokens will be folded and transposed into tokens which have $d_h$ length of subdimensions. $h$ is number of heads, $d_h$ is subspace dimension, and thus $h * d_h = d$. The definition of self-attention module is as follows:

Formula 8:

$$A^{(b)} = softmax\left(\frac{Q^{(b)} \cdot K^{(b)^T}}{\sqrt{d_h}}\right)$$

Formula 9:

$$O^{(b)} = A^{(b)} \cdot V^{(b)}$$

$Q^{(\mathrm{b})}$, $K^{(b)}$, $V^{(b)} \in R^{(h \times n \times d_h)}$ are $Q$, $K$ and $V$ tokens for self-attention module in neural block $b$, which are projected from input $x_{(n)}$ tokens. ($\cdot$) denotes matrix multiplication. $A^{(b)} \in R^{(h \times n \times n)}$ is attention map of neural block $b$, while $O^{(b)} \in R^{(h \times n \times d_h)}$ is the output of self-attention module in neural block $b$. For $A^{(b)}$, values in column $i$ denote the coefficient factors of $i^{th}$ token for every other tokens. Through softmax function, sum values of every column in $A^{(b)}$ equals to 1.

Formula 10:

$$\nabla \mathrm{A}^{(L-1)} = \frac{\delta Vs}{\delta \mathrm{A}^{(L-1)}} = \delta \mathrm{O}^{(L-1)} \times \mathrm{V}^{(L-1)}$$

$\nabla \mathrm{A}^{(L-1)}$ denotes derivatives of attention map in last layer of transformer. $\delta$ $\frac{\delta Vs}{\delta \mathrm{A}^{(L-1)}}$ denotes derivatives of visualization scores for attention map, which is calculated by dot multiplication of attention output derivative $\delta \mathrm{O}^{(L-1)}$ with $\mathrm{V}^{(L-1)}$.

Formula 11:

$$\overline{A^{(L-1)}} = E_h\left(\nabla A^{(L-1)}\right)$$

Finally, $E_h$ means computing mean value of derivatives for every head in attention map of last layer.

## 3.4 Obtaining interpretability map for images.

Original shape of interpretability map obtained by our technique is a $n \times n$ squared matrix $C$, in which $n$ represents length of input sequences of transformer model. In forward propagation, only $cls$ token is preserved for final MLP classification, and thus only first column of attention derivatives has actual values, while values on other columns are zeros. We collected values on this column and drop out the first value that was calculated by multiplication of $cls$ token by itself.

All vector values could be designated back to corresponding positions of original image. Thus, we reshaped this column of vectors back into $\sqrt{n-1} \times \sqrt{n-1}$ sized squared image. Finally, we upsampled and recovered this small image into original image through bilinear interpolation.

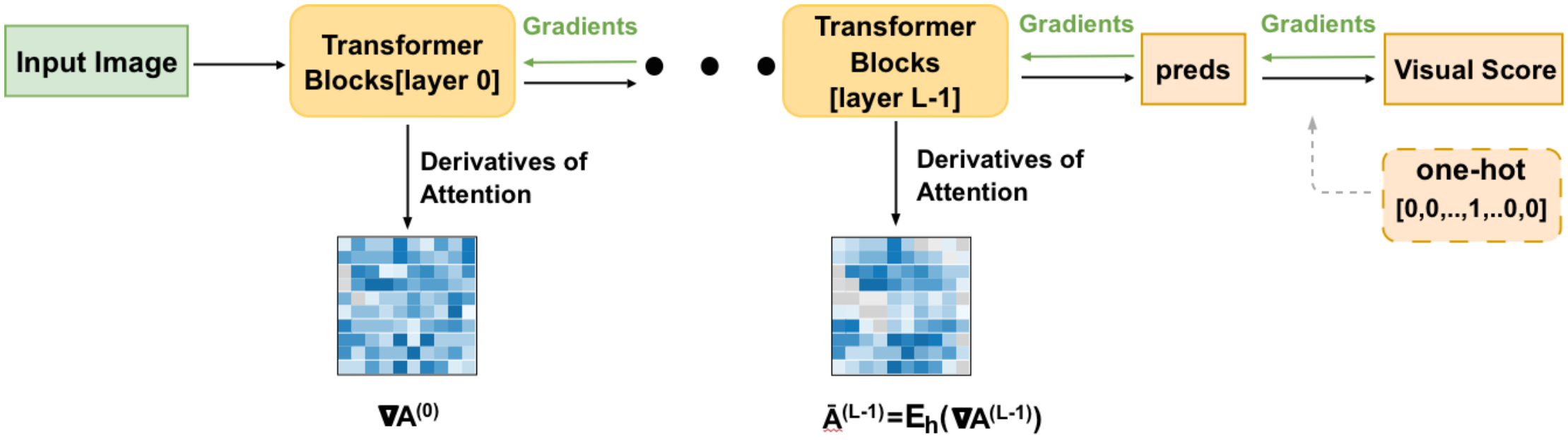

**Figure 1. Illustration of technique used for vision transformer interpretability in our work.** First, we dot multiplication of prediction values with one dimensional one-hot array to compute a visualization score. Then, we back propagate this visualization score. Derivatives of self-attention block in last layer would be collected. Values on first column will be used for reconstruction of a squared image, which would then be bilinearly interpolated into image with original size.

## 4. Experiments

For a variety of perturbation experiments, we performed them on three types of pretrained ViT models. We used both of small, base and large ViT models. Small ViT has 8 layers with dimension of 768, in which each layer has 12 self-attention heads and 3 of MLP ratio. Base ViT has 12 layers with dimension of 768, in which each layer has 12 heads and 4 for MLP ratio. Large ViT has 24 layers with dimension of 1024, in which each layer has 16 heads and 4 of MLP ratio. **(**Table 1**)**

**Table 1. Parameters of different ViT models in this study.**

| | Layers | Dimensions | Heads | MLP ratio | Accuracy(%) |
|---|---|---|---|---|---|
| Small ViT | 8 | 768 | 12 | 3 | 47.2 |
| Base ViT | 12 | 768 | 12 | 4 | 80.6 |
| Large ViT | 24 | 1024 | 16 | 4 | 82.2 |

Three types of pretrained ViT models perform evaluation in ImageNet validation[42].

For the inference process, we first cropped input image into a series of 16 * 16 sized patches, then flattened, normalized and linear projected them into a row of tokens. We also concatenated a class token to the left of above-mentioned tokens and added them with a row of positional embeddings, in which $cls$ token would be finally used for classification tasks.

**Baseline techniques:**

Three types of baseline techniques were used in this work: attention maps, gradients-based techniques, as well as relevance back propagation methods. In this work, we chose attention rollout method as baseline and use it to represent attention map technique line (1). Attention rollout method would collect all of attention maps alongside forward propagation, and computed multiplication scores for these maps.

Gradients based method belongs to second common visualization technique. Previous researchers have proposed gradients class activation maps (GradCAM) in CNN networks [18], in which original version of GradCAM would use derivatives of last convolutional layer of CNN model. Besides, such derivatives needed to be augmented by point multiplication with derivatives of original image. In our work, we revised its original version by using derivatives of attention maps of last ViT layer, and we still preserve the augmentation steps in benchmark tests.

Third visualization technique belongs to relevance-based method. We here used visualization technique proposed by Hila et al., [21] as baseline method, in which relevance and derivative scores of attention map from every layer would be collected and integrated for final visualization.

**Experimental settings for evaluation:**

First datasets used in this work is ImageNet 2012 (ILSVRC) validation sets, in which 50,000 images from 1000 classes have been deposited[42]. We first performed classification tasks using three types of pretrained ViT models (small ViT, base ViT, and large ViT) [43] on ImageNet validation sets to obtain baseline accuracy of these ViT. And then, we followed research tradition of reporting results of both of positive and negative perturbation experiments as follows.

For positive perturbation experiments, we used different types of visualization technique to extract heatmap. Original pixel regions covered by such heatmaps were then extracted using Otsu algorithm and be used for classification again. For this type of experiments, if interpretability heatmap is reliable, we could observe that regions covered by such heatmap could still obtain an acceptable prediction accuracy, which also means that such regions of pixel were crucial for model classification performance. Besides, we gradually erased pixels of most and measured area under curves (AUC) of model accuracy at every erasure interval.

For negative perturbation experiments, we gradually erased pixels of most irrelevant to that of most relevant. During such erasure of 10% to 90% of pixels, we measured area under curves (AUC) of model accuracy at every erasure interval. For this type of experiments, if interpretability is performant, accuracy of model could still sustain for a period of time during process of erasure.

Besides, to better evaluate performance of heatmap in image segmentation tasks, we also implemented techniques in PASCAL VOC segment datasets[44]. 2913 images from 20 classes have been deposited in this dataset. Every image in PASCAL VOC segment datasets has a series of semantic segment labels which could be used as targets for evaluation of heatmap performance. Different types of heatmap technique would be used for extraction of original pixel regions for further comparison with preprepared true targets. In this work, we used mIoU as metrics for comparison of two selected heatmap techniques (one if our AttendCAM, the other is the most performant one in previous perturbation tests).

To quantitatively assess the computational cost and practical applicability of different explainability methods for Vision Transformers (ViTs), three metrics were employed: per-image heatmap generation time (Time), peak GPU memory usage (GPU Memory), and image processing throughput (Throughput). All experiments were conducted under identical computational conditions using a pretrained ViT-B/16 model with an input resolution of \(224 \times 224\) pixels, a batch size of 1, and single-precision floating-point (FP32) computation. A total of 500 images were randomly sampled from the ImageNet-1K validation set, with the random seed fixed at 42 to ensure that all explainability methods were evaluated on the same set of images. The measured execution time included the forward pass, method-specific backpropagation or relevance propagation, heatmap generation, and bilinear interpolation. Additional overhead associated with image loading, data preprocessing, host-to-device data transfer, and visualization storage was excluded. Each method was evaluated in three independent runs, with the execution order randomized across runs to minimize potential order effects. Furthermore, the computational efficiency metrics were analyzed in conjunction with the target-class foreground intersection over union (IoU) on the PASCAL VOC dataset to characterize the trade-off between object localization performance and computational efficiency.

# 5. Results

## Qualitative evaluation of different heatmaps

Figure 2 shows results of comparison of our AttendCAM with other types of baseline visualization technique. As we can see, heatmaps obtained by baseline visualization technique are inconsistent, while heatmaps obtained by ours are clearer and more stable.

Besides, as pointed by previous researchers [21], forward propagation techniques such as attention rollout could not obtain class specific maps. As we can see, our technique AttendCAM, GradCAM as well as relevant back propagation could indeed provide class specific visualization results. (Figure 3)

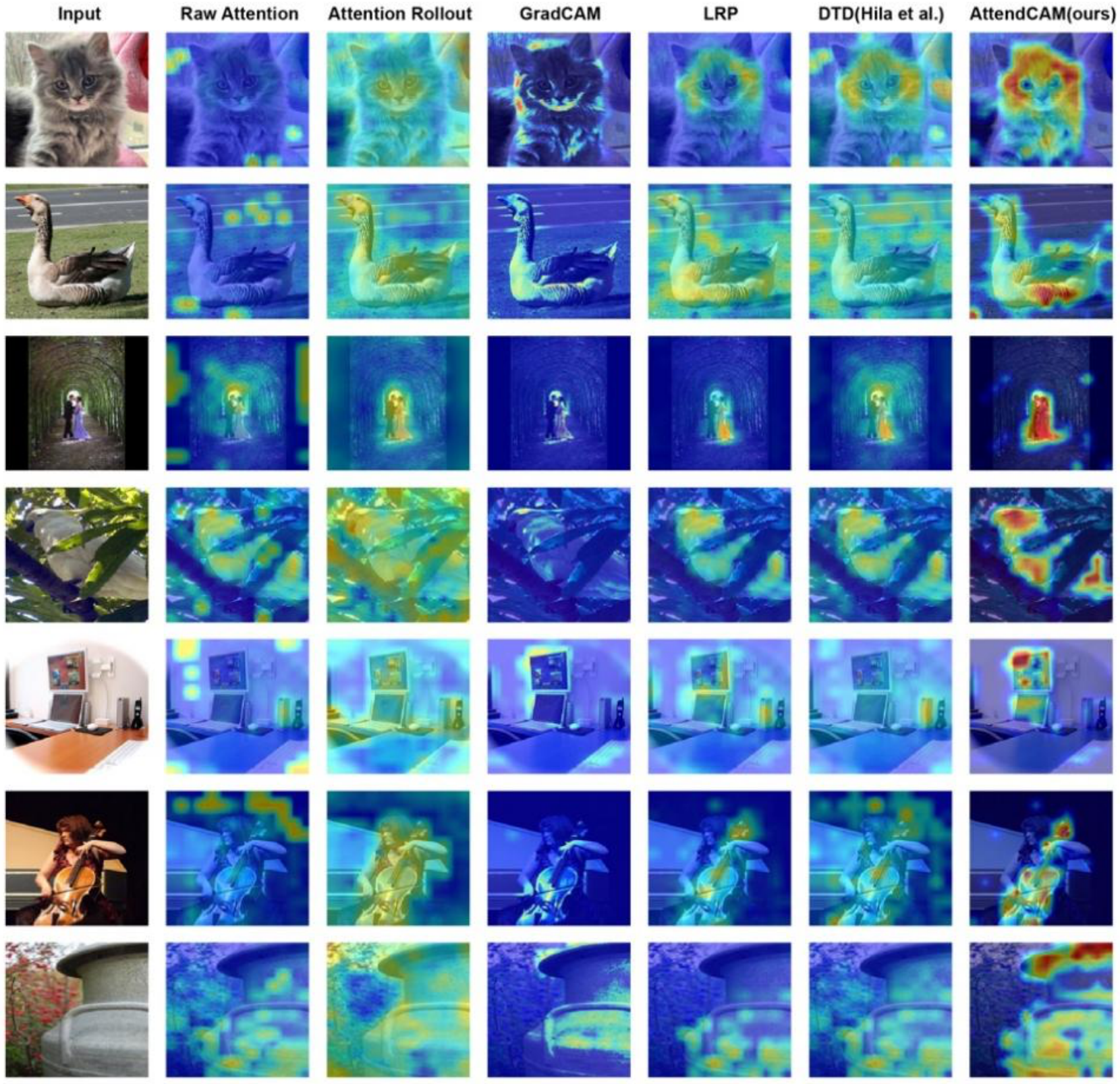

Figure 2. **Sample results.** We can see that our AttendCAM produced most accurate visualization images.

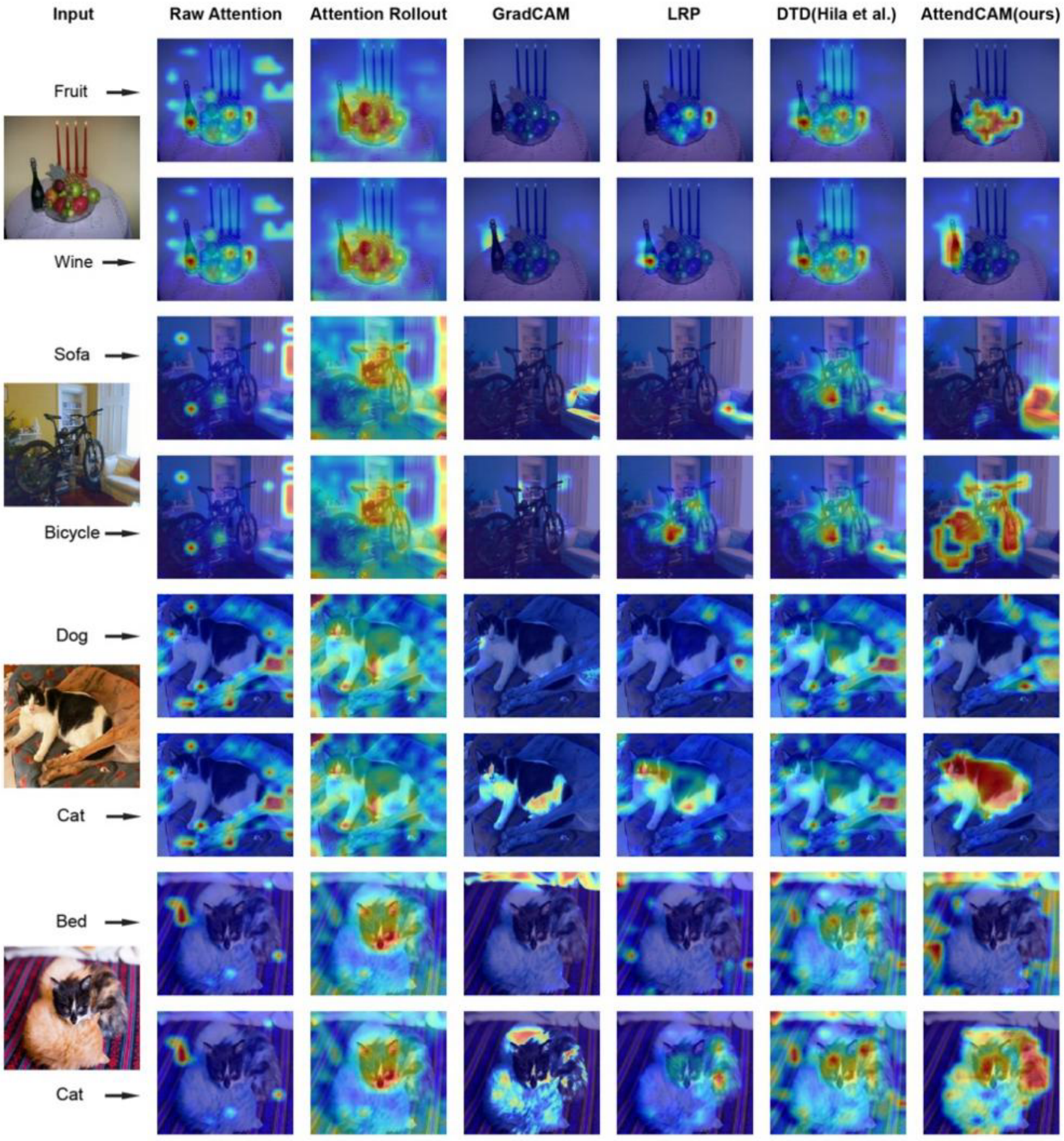

Figure 3. **Class specific visualization.** For every image, we provide two types of class specific visualization image. Techniques in first 3 columns could produce class specific maps. However, attention rollout method could not make class specific maps.

## Quantitatively formula of heatmap classification performance

We used three types of ViT models to perform various heatmap evaluation in ImageNet 2012 (ILSVRC) (50,000 images from 1000 classes) (Table 1). As we can see, among three types of class activated heatmap methods (AttendCAM, GradCAM as well as relevance back propagation), our method obtained most performant results among all three types of models. (Table 2). Although attention rollout method obtained better results in base and large models, this technique could not obtain class specific heatmap and its performance is not consistent amongst three ViT models.

It is noteworthy that not only our method could obtain stable results among three types of ViT models, but also its performance seemed to be correlated with architectures of used ViT models.

**Table 2. Classification performance of pixel regions covered by types of heatmap in ImageNet tasks (positive perturbation experiments with Otsu algorithm).**

| | **Small ViT (%)** | **Base ViT (%)** | **Large ViT (%)** |
|---|---|---|---|
| AttendCAM (ours) | **37.8** | **53.3** | **43.6** |
| Relevance (Hila et al.) | 4.7 | 50.0 | 33.7 |
| GradCAM | 7.2 | 7.2 | 4.8 |
| Attention rollout | 18.0 | **65.3** | **65.0** |

We compared performance of different types of heatmaps using types of ViT models. Desired classes used in these experiments were true labels in ImageNet. As the value increases, the heatmap more accurately localizes the classification-relevant regions.

Since positive perturbation experiments showed that heatmap classification performance seemed to be correlated with architectures of ViT models, we then tried to propose a relatively simple formula to describe relationship of heatmap classification performance with known model performance and its architectures.

To our best of knowledge, we are the first to propose a predictive formula for heatmap classification performance, which is based on model performance as well as model architecture.

Formula 12:

$$\text{accuracy of heatmap} \approx \text{model predictive accuracy} \times (\frac{8}{\text{heads of attention}})$$

For example, when we used classification accuracy and architecture parameters (i.e., heads of attention) of three ViT models (small: 12 heads, base: 12 heads, large: 16 heads) on the right of formula 12, we obtained predictive heatmap classification accuracy of 0.315, 0.537 and 0.411, which are very approximate to results of 0.378, 0.533 and 0.436 observed in above mentioned positive perturbation experiments. (Table 2)

Given the fact that positive perturbation experiments were performed on ImageNet 2012 (ILSVRC) which has 50,000 images from 1000 classes, we believe that our formula is convincing and our heatmap technique is simple, better and quantitatively predictable.

## Positive and negative perturbation experiments

In Table 3, we used types of models and various heatmap techniques to perform negative perturbation experiments in ImageNet 2012 (ILSVRC). As mentioned earlier, we gradually erased relevant or irrelevant pixels from 10% to 90% and calculated corresponding AUC of classification accuracy curve during process of erasure.

For small ViT, our AttendCAM obtained highest AUC values, which was consistent with previous findings in positive perturbation experiments. The markedly lower positive perturbation values indicate greater sensitivity to high-attribution regions, and this sensitivity is particularly pronounced for AttendCAM in the small ViT setting. Since AttendCAM outperforms both GradCAM and raw attention in the two perturbation experiments, its heatmaps more effectively capture critical evidence. The absence of a corresponding deterioration under negative perturbation suggests that this advantage is not achieved by erroneously perturbing low-attribution regions. Taken together with Table 2, these results indicate that the threshold setting exerts a considerable influence on AttendCAM’s performance. Compared with relevance back propagation, our method does not need to construct specialized relevance function for ViT model, and thus is much simpler and predictable as mentioned earlier.

**Table 3. AUC of classification performance of heatmap in ImageNet tasks (positive and negative perturbation experiments).**

| | **Positive perturbation** | | | **Negative perturbation** | | |
| --- | --- | --- | --- | --- | --- | --- |
| | Small ViT (%) | Base ViT (%) | Large ViT (%) | Small ViT (%) | Base ViT (%) | Large ViT (%) |
| AttendCAM (ours) | **3.58** | **19.72** | **19.51** | **20.26** | **40.74** | **38.27** |
| GradCAM | 9.86 | 28.99 | 29.32 | **20.59** | 39.51 | 41.03 |
| Raw attention | 5.89 | 17.49 | 20.10 | 13.30 | 38.88 | 34.35 |
| Attention rollout | 6.08 | 14.63 | 16.92 | 17.67 | 43.94 | 42.54 |
| DTD (Hila et al) | **3.29** | **10.97** | **13.42** | 18.86 | 47.50 | **45.12** |
| LRP | 3.93 | 12.23 | 14.37 | 17.34 | **46.12** | 44.03 |

We first made heatmapping according to true labels in ImageNet. For positive perturbation, as the value increases, the heatmap more accurately localizes the classification-relevant regions. For negative perturbation, as the value increases, the heatmap more accurately filters out classification-irrelevant regions.

## Segmentation experiments

Table 4 shows segmentation performance of AttendCAM and other baseline techniques in publicly available open-sourced PASCAL VOC segment datasets using mIoU as metrics[44]. Relevance back propagation technique has been identified as best baseline heatmap in previous perturbation experiments. Thus, it has been selected as baseline here in segmentation experiments. For small, base and large ViT models, our AttendCAM had achieved 0.485, 0.490 and 0.498 of mIoU, which had a mean value of 0.491. In contrast, baseline relevance back propagation method achieved 0.454, 0.473 and 0.533 of mIoU, which had a mean value of 0.520. Thus, our method is also competitive in this segmentation tasks.

**Table 4. mIoU values computed by comparison of image excised by heatmap and true labels in publicly available open-sourced PASCAL VOC segment datasets.**

| | Small ViT(%) | Base ViT(%) | Large ViT(%) | Average (%) |
|---|---|---|---|---|
| AttendCAM (ours) | **48.5** | **49.0** | **49.8** | **49.1** |
| Relevance (Hila et al) | 45.4 | **57.3** | **53.3** | **52.0** |
| GradCAM | 42.5 | 42.4 | 42.6 | 42.5 |
| Attention Rollout | 44.2 | 50.4 | 43.0 | 45.9 |

As the value increases, the heatmap more accurately localizes the classification-relevant regions.

## Ablation experiments

Our heatmap technique has already been very simple, and thus we here only performed two kinds of its variants for ablation experiments using base ViT models. They are: (1) attention gradients in layer 0; (2) attention gradients in layer 10.

We used positive perturbation experiments mentioned earlier as benchmark for evaluation of such two ablation experiments. (Table 5) We found that results of attention gradients in layer 0 is worst since we already knew that shallower the layer, poor extraction ability it has. Also, performance of layer 10 is slightly lower than that of our AttendCAM. Thus, our AttendCAM, computed by activation of weights of v with derivatives of attention outputs, has been proved to be best in all kinds of visualization methods.

**Table 5. Performance of two variants of our AttendCAM in positive perturbation**

**experiments in ImageNet.**

| | Small ViT (%) | Base ViT (%) | Large ViT (%) |
|---|---|---|---|
| First layer | 12.6 | 44.88 | 42.12 |
| Last layer | **37.87** | **53.3** | **43.66** |

We first made heatmapping according to the first layer and last layer of three types of ViT in ImageNet. As the value increases, the heatmap more accurately localizes the classification-relevant regions.

## Comparison of Computational Efficiency and Localization Performance

Table 6 summarizes the computational efficiency and object localization performance of the evaluated class-specific explainability methods on ViT-B/16. The methods exhibited distinct performance profiles in terms of heatmap generation time, GPU memory usage, and localization accuracy. AttendCAM incurred the lowest computational cost, achieving a mean heatmap generation time of 23.66 ms per image, a peak GPU memory usage of 798.23 MB, and a throughput of 37.64 images/s. DTD achieved the highest localization accuracy, with an IoU of 57.3%, at a substantially higher computational cost and 1,142.24 MB of peak GPU memory (Table 6). These results demonstrate that AttendCAM enables class-specific spatial localization at a substantially reduced computational cost. (Figure 4)

**Table 6. Comparison of computational efficiency and localization performance of different explainability methods on ViT-B/16.**

| Method | Time (ms/image) ↓ | P95 (ms) ↓ | GPU Memory (MB) ↓ | Throughput (images/s) ↑ | IoU (%) ↑ |
|---|---|---|---|---|---|
| DTD (Chefer et al.) | 146.86 | 148.40 | 1,142.24 | 6.83 | **57.3** |
| Grad-CAM | 26.25 | 32.24 | 798.84 | 34.95 | 42.4 |
| AttendCAM (Ours) | **23.66** | **27.23** | **798.23** | **37.64** | **49.0** |

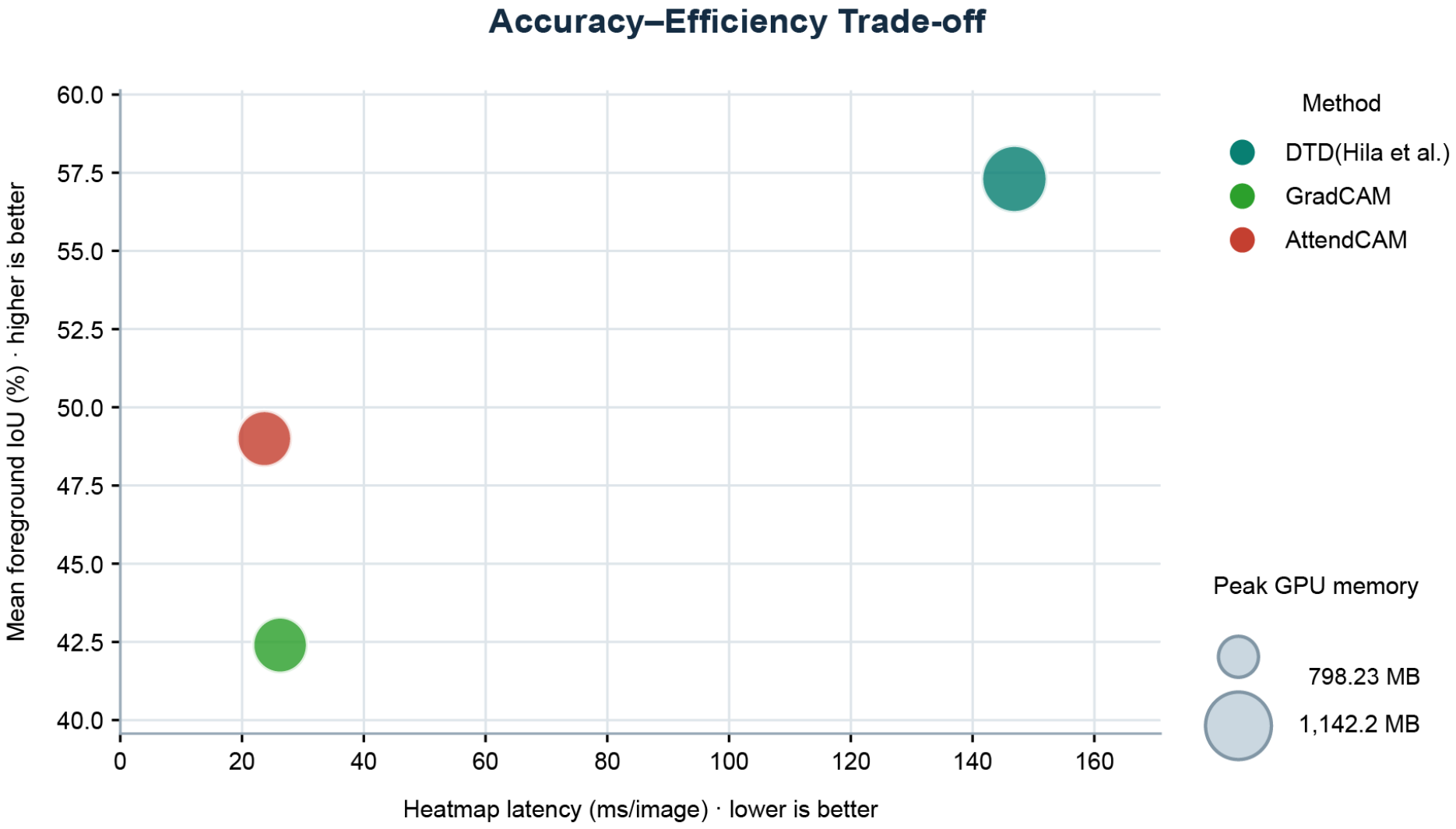

**Figure 4. Comparison of heatmap latency and localization performance.**

## 6. Conclusion

Classical computer vision field is accustomed to visualize features in forward propagation for understanding mechanism of neural nets. This idea has also been adopted for interpretability of vision transformers. In vision transformer, attention maps could be viewed as an indicator diagram, in which class token could be viewed as a series of contributions of each token made for final classification. Although this understanding is very intuitive, this method would extract features of different classes indifferently, and thus could not achieve purpose of class specific visualization.

Relevance back propagation technique is currently the best visualization technique in literature, which would first back propagate relevance score of desired class (normally set as 1) through neural nets, and then dot multiply attention relevance scores with derivatives, and finally integrated such scores across every layer. We found in the baseline experiments that such technique is relatively complex which necessitate construction of specific relevance back propagation functions for ViT model, while its performance is still slightly lower than AttendCAM we proposed here.

To our best of knowledge, our AttendCAM has achieved three innovations here. Although we followed GradCAM technique line, we successfully revised and quantitatively evaluated it in ViT models. In its original version for CNN, derivatives of last convolutional layer are rather coarse, which has to be reinforced by derivatives of original image. Our work has found that feature extraction ability of last layer in ViT is already powerful that derivatives of attention map in last layer is sufficient to exhibit excellent interpretability performances.

Our AttendCAM completely abandoned attention maps and relevance back propagation, which largely simplified work of interpretability for ViT models. We showed quantitatively that derivatives of attention map, computed by dot multiplication of weights of $v$ with derivatives of attention outputs, could provide best interpretability scores. It is noteworthy that weights of $v$ in vision transformer do not have fixed parameter weights. Thus, in contrast to traditional wisdom, although weights of $v$ in ViT are flexible, AttendCAM still showed good visualization results in our experiments.

For the first time, we found that heatmap classification performance is linearly correlated with classification performance of original ViT models, that is to say, the accuracy of the heatmap is roughly equal to the classification accuracy of the original ViT multiplied by the ratio of eight to the number of attention heads. This linear correlation suggests that, performance of heatmap depends on classification performance of original model. Better predictive ability model has, more reliable our AttendCAM heatmap is. In contrary, it is also reasonable to speculate that in order to further improve classification ability of ViT, improvement of its feature extraction ability is a reliable technical direction. Thus, we believe that self-supervised techniques including DINO, MAE, I-JEPA, V-JEPA have hopes of simultaneously improving predictive ability of ViT models as well as its heatmap representative ability.

In future, lots of “time event” types of data needed to be analyzed in fields of medicine and industry. For example, medical pathological whole slide images (WSI), which has been modeled for prediction of prognosis and treatment outcomes, perhaps need to be deciphered by such heatmapping according to specific classes of outcomes. Also, in robotic field, many researchers have been trying to integrate visual and action signals for establishment of prediction models. In such circumstances, derivative method proposed here may play an important role in action planning for classical model predictive control (MCP). We believe that AttendCAM proposed here may need more focus and validation in relevant scientific fields in near future.

ViT models have become cornerstone in classical image classification and segmentation tasks. In future, it will still play an important role in self-supervised learning tasks. Simple, better, and quantitatively predictable interpretability techniques may become more and more important. We here followed derivative technique, but for the first time quantitatively show that, giving up both of attention maps and relevance back propagation, derivatives of attention map itself, computed by multiplication of weights of $v$ with derivatives of attention outputs in last layer, is sufficient for optimal interpretable visualization.

## Contributions:

Conceptualization: T.D., H.S., L.Y. and L.W. Computational analysis: H.S., L.Y., T.D., and Y.Z. Data collection, processing and curation: B.L., Y.X., L.Z., X.Z., A.Y., Z.Y. and H.S. Experiments and sample preparation: H.S., L.Y., Y.Z. and T.D. Resources: T.D. and L.W. Software implementation and testing: H.S., L.Y., T.D., Y.Z., B.L. and Y.X. Visualization: H.S., L.Y. and T.D. Writing—original draft: T.D., H.S., L.Y., B.L., Y.Z. and Y.X. Writing—review and editing: L.Z., X.Z., A.Y., Z.Y. and L.W.

## Declaration of competing interest

The authors declare that they have no known competing financial interests or personal relationships that could have appeared to influence the work reported in this paper.

## Data availability

Our codes and datasets were open-sourced which could be used for reproduction, please check:https://github.com/StevenLabs2027 /AttendCAM.